\documentclass[letterpaper, 10pt, twocolumn]{article}
\usepackage{clean}
\shorttitle{Tactile sensors and passive compliance}

\usepackage{adjustbox}
\usepackage{graphicx}
\usepackage{subfig}
\graphicspath{{./figs}}
\usepackage{epsfig}
\usepackage{booktabs}

\usepackage{amsmath,amssymb,amsfonts}
\usepackage{algorithm2e}
\usepackage{xcolor}
\usepackage[colorlinks=true, linkcolor=black, urlcolor=cyan, filecolor=black, citecolor=black]{hyperref}
\usepackage{url}
\usepackage{amsmath,bm}
\usepackage{multirow, makecell}
\usepackage{adjustbox}
\usepackage{comment}
\usepackage{microtype}

\usepackage{cite} 

\begin{document}
\title{Tactile sensors on Fin-Ray fingers \\ { \Large for high-speed, high-accuracy robotic assembly} }
\author{Maria Luise Buschmann$^1$,~Richard Hartisch$^1$,~Jörg Krüger$^{1,2}$,~Kevin Haninger$^2$
\thanks{\noindent$^1$ Department of Industrial Automation Technology at TU Berlin, Germany. \\ $^2$ Department of Automation at Fraunhofer IPK, Berlin, Germany.  \\ This work completed while MB and RM were at TU Berlin. Corresponding author: Kevin Haninger { \footnotesize \tt kevin.haninger@ipk.fraunhofer.de} \\ Video at \url{https://youtube.com/shorts/Vry2bCzNbG0}}}

\maketitle

\begin{abstract}
Soft fingers can compensate for geometry variation in both the grasping and insertion phases of assembly---even at high-speed due to passive, low-inertia compliance. However, compliant fingers typically have limited positioning accuracy due to unmeasured and complex finger deformation; limiting their use in high-speed assembly. We address this by integrating commercial tactile sensors to a medium-stiffness adapted Fin-Ray finger. We use these sensors to (1) localize grasped objects in the fingers and (2) detect contact conditions during assembly. We show that even simple tactile methods, e.g. calculating the pressure centroid, can compensate for $\pm 7$~mm of pose deviation. We benchmark the proposed tactile-guided assembly against passive search strategies and re-grasping methods. The results demonstrate that tactile-guided assembly improves tolerance to object translation while maintaining assembly speed, with additional improvements observed when combined with passive search and re-grasping methods. However, the compensation for object rotation remains limited.

\end{abstract}

\section{Introduction}
In robotic assembly, there is typically a tradeoff between speed and adaptability. Repeatable tasks can be done near the robot speed limits, whereas tasks which involve variation in object geometry or pose often require solutions which are not capable of the same high-speed performance. 
\begin{figure}[ht]
    \centering
    \includegraphics[width=\linewidth, trim={1cm 3cm 0 0}, clip]{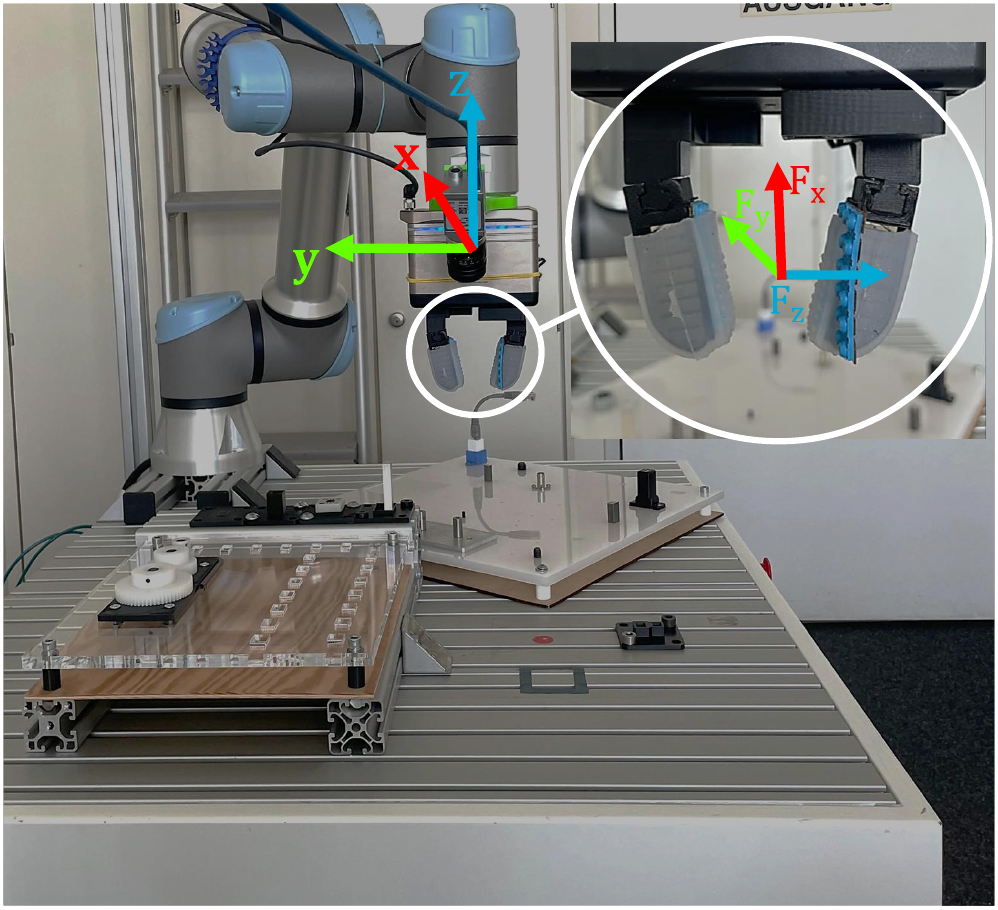}
    \caption{Proposed fingers with structured compliance and tactile sensors, mounted in the validation environment including the task board and re-centering magazines for repeatable experiments. \label{fig:exp_setup}}
\end{figure}
While AI methods continue to improve the vision-based adaptability and generalizeability of robots, today they do not have the fine-motor skills required for industrial, tight-tolerance assembly \cite{kang2025robotic}. For many of these tasks, a `final centimeter' adaptation is necessary, handling alignment, jamming and other assembly errors \cite{kang2025robotic}.  

Soft robotic fingers can achieve the `final centimeter' adaptation, where either variation in the object geometry or assembly pose is compensated by deformation in the fingers \cite{shintake2018}. However, such fingers are usually unsuited to tight-tolerance assembly tasks for several reasons: grasp stability is often limited for precision grasps \cite{stabile2022} and finger deformation is typically unmeasured. This leads to uncertainty in the grasped object pose, where occlusions and camera visibility can limit the visual-servo compensation. The finger deformation can be measured with a camera \cite{liu2022gelsight, taylor2022} or soft sensors \cite{jang2025tactile}, but these approaches are often bulky or lack the sensor stability necessary (respecitvely). Furthermore, fingers which are too compliant are usually not capable of applying the assembly force required for many assembly tasks.

To address this gap, this paper extends a previously-proposed structured compliant finger \cite{Hartisch2023} with commercial tactile sensors (Xela uSkin) which have a 5mm tactile resolution as seen in Figure \ref{fig:exp_setup}. We propose a silicone-cover based integration of the sensors and several simplified signal processing methods for the tactile sensors, including center-of-pressure. We then apply this solution to three tasks from the NIST task board, comparing achieved tolerance window and assembly time. The approach is benchmarked against passive search strategies and an external pose-correcting magazine, showing that simple tactile sensor evaluation without search can achieve more than a centimeter of compensation while adding only $44$~ms to the assembly time. CAD files, signal processing and results are publically available \footnote{ \url{https://github.com/mariabuschmann/Master-s-thesis-Buschmann}}.

\section{Related work}
Soft grippers conform to objects whose geometry is not known precisely \cite{shintake2018}; allowing objects with geometry variation to be grasped. This same property allows the fingers to compensate for external forces applied to the grasped object, which allow for passive compensation of alignment error \cite{Hartisch2023}. However, a low stiffness finger has issues such as slip \cite{taylor2022}, limited force capacity \cite{liu2021, park2020}, loss of accuracy \cite{li2021a}, and grasp stability \cite{stabile2022, jang2024soft}.  Compliance can also be introduced at the wrist instead of the fingers \cite{shirasaka2026robust}, but then adaptation of the grasp surface to variation in object geometry is lost. A design compromise is a medium-stiffness finger, which can allow the lateral compensation of geometry errors while allowing sufficient insertion force \cite{Hartisch2023, lee2026fin}. 

Tactile sensing has a wide variety of sensor modalities, from soft strain sensors \cite{massari2020}, internal-camera based deformation \cite{taylor2022}, piezo-electric and other sensing principles---for a recent review, please see \cite{luo2025tactile}. Tactile sensing can be integrated to Fin-Ray fingers through cameras \cite{liu2022gelsight}, which increases the bulk of the fingers, a critical limitation for some tight enclosure applications. Alternatively, the deformation can be transferred to a base plate which is then measured by a camera system in the base plate \cite{nam2026tacfinray}, which slims the fingers. 

Tactile sensors provide information to both internal grasp state and external interaction between grasped object and environment. Tactile sensors have also been used for slip control in parallel grippers \cite{Costanzo2018}, but slip detection alone does not allow compensation of alignment error. High-resolution tactile sensors can be used to estimate in-hand pose \cite{zhang2025tacsem, taylor2022}. However, many tasks do not need a full object pose detection; and simplified tactile signal-processing methods may be sufficient to meet industrial requirements. 

In addition to pose, the force exerted by soft fingers can be estimated from either external camera-based observation of the deformation \cite{debarrie2021, kai2026grasp} or integrated soft strain sensors \cite{massari2020, jang2025tactile}. Such force estimates can be used to estimate the contact-phase, which can improve robustness to pose variation \cite{siburian2026phase, shirasaka2026robust}. 

\section{Finger design}
This section introduces the mechanical design of the finger and the mounting of the tactile sensor. 

\subsection{Finger design}
\begin{figure}[ht]
    \centering
    \includegraphics[width=1\linewidth]{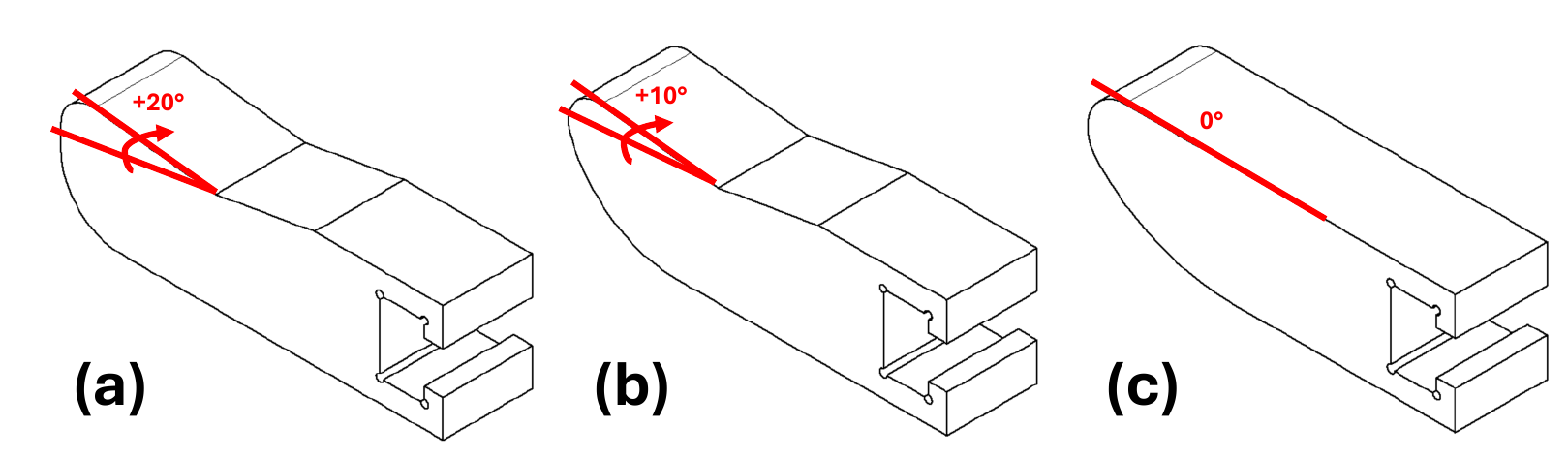}
    \caption{Base finger design with tested variation in contact surface direction. \label{fig:Design_adjustments}}
\end{figure}

The base design of the fingers uses the Fin-Ray principle with a rounded finger-tip as this allows improved compliance properties for objects grasped at the fingertip \cite{Hartisch2023}. The fingers were printed with a single $0.4$\,mm wall line with PLA+. The alignment of the inner faces has been optimized to improve contact area on a wider range of rectangular objects, testing three variants as seen in Figure \ref{fig:Design_adjustments}. The straight gripping surface combined with a $10^\circ$ mounting angle of the fingers on the gripper (seen in Fig. \ref{fig:exp_setup}) resulted in a more uniform load distribution across the finger structure, reducing strut deformation while improving adaptation to the object and increasing the contact area. Therefore, the design in Figure \ref{fig:Design_adjustments} (c) is used.

\begin{figure}[ht]
\centering
\includegraphics[width=.30\linewidth,height=4cm,keepaspectratio]{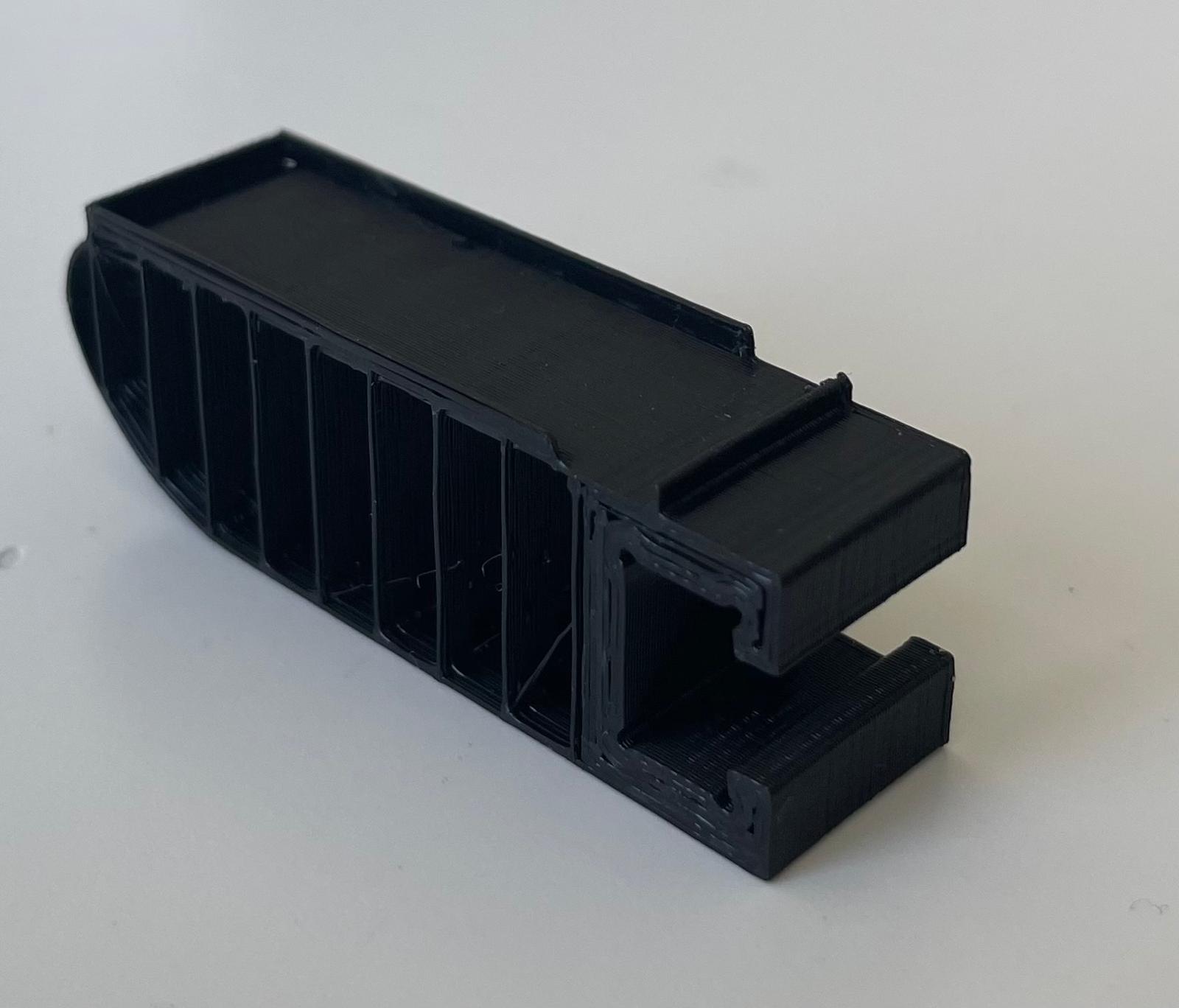}\hfill
\includegraphics[width=.30\linewidth,height=4cm,keepaspectratio]{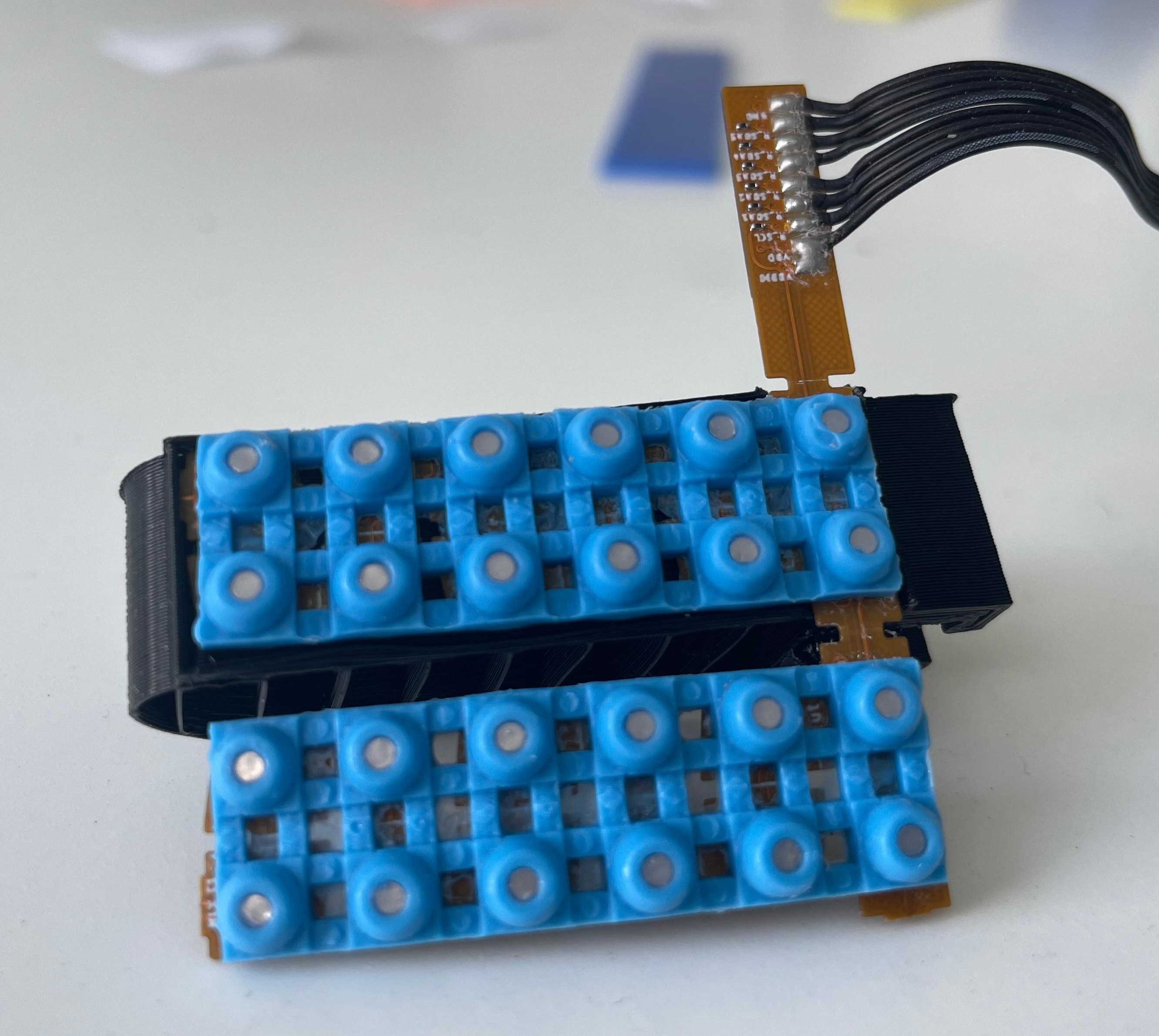}\hfill
\includegraphics[width=.30\linewidth,height=4cm,keepaspectratio]{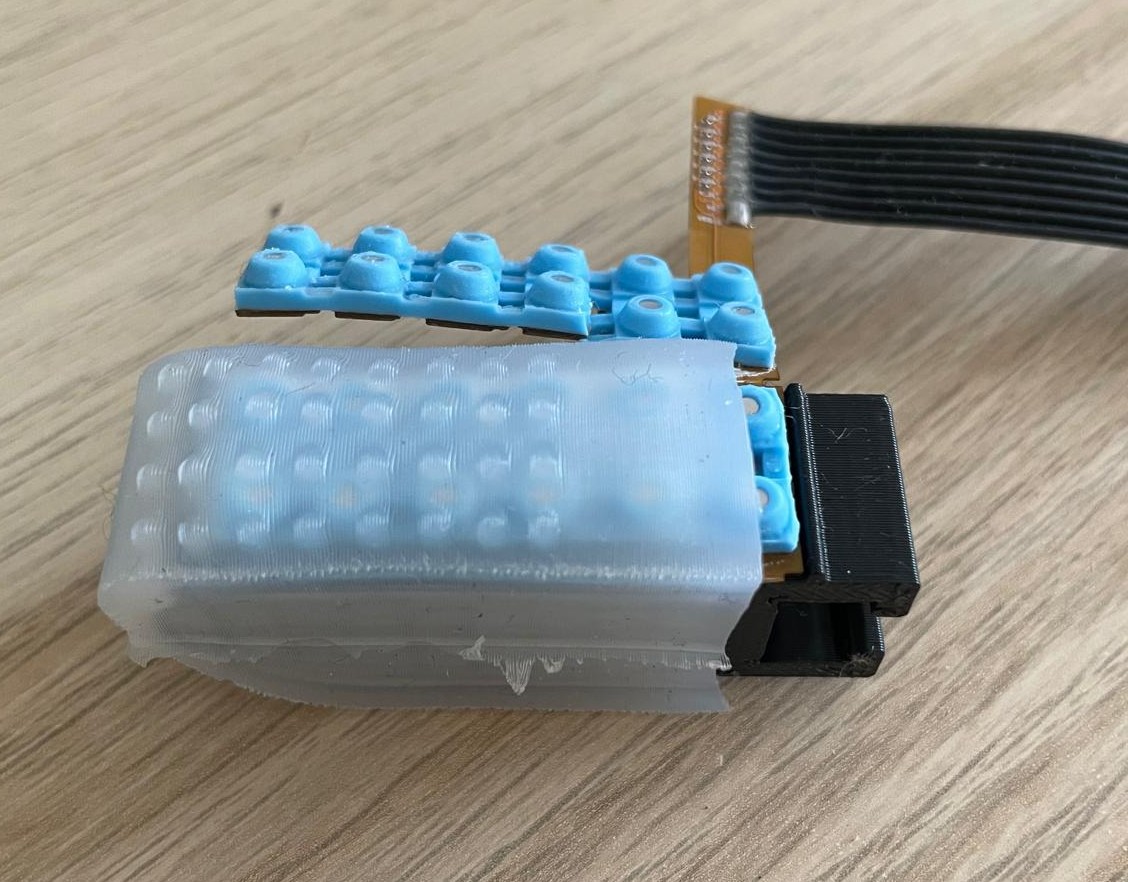}
\caption{Optimized finger design, left to right: printed finger with retaining rim, tactile array seated in the rim, and studded silicone cover fitted over the array.}
\label{fig:finger}
\end{figure}

A 1\,mm printed rim locates a XELA tactile array beneath a removable cover  as seen in Figure~\ref{fig:finger}, left. Recesses at the top are introduced to route the sensor cables without interrupting the principal contact area. 

\subsection{Sensor cover}
\begin{figure}[ht]
    \centering
    \subfloat[Studded ]{
        \includegraphics[height=2.5cm, clip]{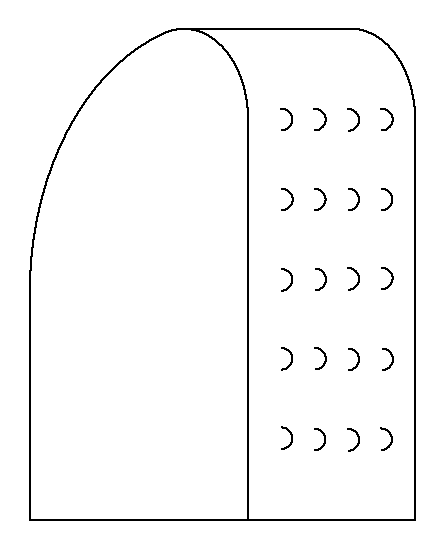}
    }
    \hspace{0.02\textwidth}
    \subfloat[Horizontal ]{
        \includegraphics[height=2.5cm, clip]{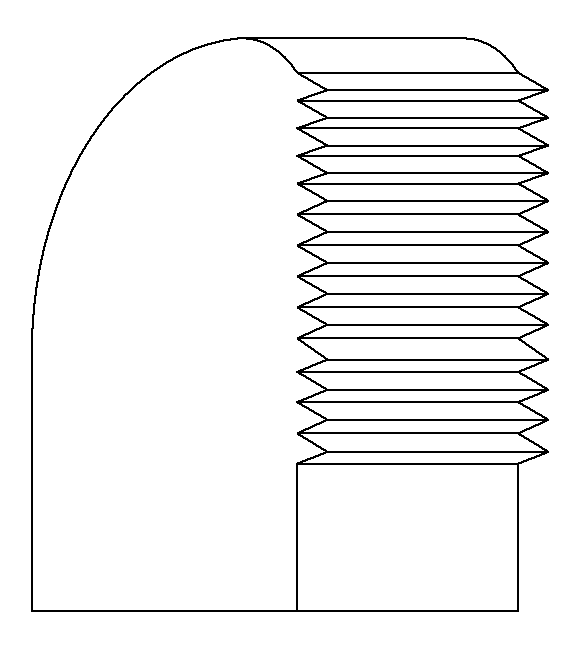}
    }
    \hspace{0.02\textwidth}
    \subfloat[Cross]{
        \includegraphics[height=2.5cm, clip]{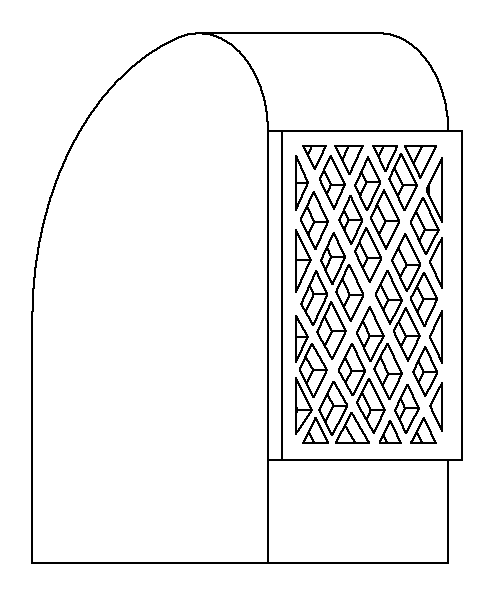}
    }
    \caption{Finger structures tested \label{fig:Cover_structure}}
\end{figure}

To retain the Xela uSkin tactile sensor as well as distribute contact forces over adjacent taxels (e.g. in the event that a corner contacts between taxels), three variants of cover design, each in three materials, is developed and tested. The designs are seen in Figure \ref{fig:Cover_structure}. The materials tested are standard 3d-printed TPU and TPE, as well as Dragon Skin 10 NV, mixed of components A and B in a 1:1 ratio and set in a vacuum chamber.

The force transmission capability of each finger cover design is compared experimentally. Each set of covers is mounted, and the rectangular KET12 object from the NIST Task Board is grasped using identical gripper settings. The robot slowly presses the KET12 block against the table surface while the resulting force is measured using the UR5e's integrated Force/Torque sensor. Sudden slippage is detected when the measured force drops by at least 2 N within a short time interval, whereas continuous slippage is identified by a gradual force decrease over a longer time window. The results in Table~\ref{tab:pads} compare the different finger cover designs under these conditions.

\begin{table}[tb]
\centering\small
\caption{Peak axial load (N) in block pressing tests. TPU: thermoplastic polyurethane; TPE: the second thermoplastic elastomer formulation.}
\label{tab:pads}
\begin{tabular}{@{}lrrr@{}}
\toprule
Surface profile & TPU & TPE & Silicone\\
\midrule
Studs & 4.89 & 2.73 & \textbf{15.04}\\
Horizontal grooves & 6.05 & 2.05 & 13.15\\
Diagonal grooves & 6.33 & 2.61 & 11.97\\
\bottomrule
\end{tabular}
\end{table}
The performance of the different cover geometries depends on the material used; different trends can be seen for TPU, TPE and Silicone. We chose cast Dragon Skin~10 NV silicone with studs with the highest peak force.


\section{Signal processing}
This section introduces the calibration and signal processing done with the tactile sensors.

\subsection{Calibration and signal pre-processing}
The sensor array measures normal and shear force in 16-bit resolution at discrete sensing elements (taxels) with 5~mm spacing. A total of 12 taxels are active on the finger. The raw measurement is not calibrated and can drift as well as present minor hysteresis (measured at $0.77\%$). To calibrate, we subtract the mean of 50 samples when the fingers are unloaded at start.  A scaling to Newtons is empirically found at $1.9e-4$ for the shear $x$- and $y$-axes and $4.1e-4$ for the normal $z$-axis. 

\subsection{Gasp quality metrics}
One application of the tactile sensor is to evalute the quality of the grasp, ideally allowing information for a re-grasp or adaptation to a later assembly pose to be derived. We first propose several metrics here, and validate in Section \ref{grasp_valid}.

\subsubsection{Number of active taxels}  
The first metric approximates the amount of contact area. A taxel \(i\) is considered \emph{active} if the measured normal force \(F_{z,i}\) (perpendicular to the sensor surface) exceeds a defined threshold \(\tau\) as 
\begin{align}
    \mathrm{active}(i) =
    \begin{cases}
        1, & F_{z,i} > \tau,\\
        0, & F_{z,i} \leq \tau.
    \end{cases}
\label{eq:active taxel}
\end{align}
where the choice of \(\tau\) is 0.1 Newton based on \cite{Han2025}; the total active taxels is then the sum of the $\mathrm{active}$ taxels as
\begin{align}
    N_{\mathrm{active}} = \sum_{i=1}^N \mathrm{active}(i).
\end{align}

\subsubsection{Force values}  
For all active taxels \(i \in A_f\) (set of active taxels of finger \(f\)), the following values are computed:

\begin{align}
\label{forces}
    F_{\min}^{(f)}     &= \min_{i \in A_f} F_{z,i} \\
    F_{\max}^{(f)}     &= \max_{i \in A_f} F_{z,i} \\
    \bar{F}_z^{(f)}    &= \frac{1}{|A_f|} \sum_{i \in A_f} F_{z,i} \\
    \sigma_{F}^{(f)}   &= \sqrt{ \frac{1}{|A_f|} \sum_{i \in A_f} \big( F_{z,i} - \bar{F}_z^{(f)} \big)^2 }
\end{align}
where $F_{\max}^{(f)}$ and $F_{\mathrm{min}}^{(f)}$ denote the maximum and minimum normal force, while $\bar{F}_z^{(f)}$ represents the mean normal force, respectively. 
Furthermore, $\sigma_{F}^{(f)}$ quantifies the uniformity of the force distribution, where a low value indicates evenly distributed forces and thus higher grasp quality~\cite{Roa2015}.

\subsubsection{Center of Pressure ($CoP$)}  
\label{sec:cop}  
The \emph{CoP} of a finger condenses the force distribution into a weighted centroid as
\begin{align}
    COP_{\mathrm{x}}^{(f)} = \frac{ \sum_{i \in A_f} x_i F_{z,i} }{ \sum_{i \in A_f} F_{z,i} },
\label{COP}
\end{align}
where the coordinate \((x_i)\) denotes the taxel positions in world coordinates. The \emph{CoP} thus corresponds to the centroid of the contact force distribution \cite{Costanzo2018}.

In addition, based on these metrics, the following values were calculated:

\begin{itemize}
    \item Mean normal force of taxels 1–5 (left taxel column) and 7–11 (right taxel column)  
    \item Optimal CoP ($CoP_{opt}$) value in the $x$-axis, defined as the exact midpoint between the taxel positions along the $x$-axis, as well as the respective distance to the measured $CoP_x$ in positive or negative direction.  
\end{itemize}

\section{Evaluating grasp quality \label{grasp_valid}}
The tactile sensors can provide information to the grasp which can be used to correct the grasp or adapt the insertion policy. To gain an understanding of how relative grasp pose affects the sensor signals, this section investigates several simplified metrics of the grasp and sees how they relate to relative pose. 

\begin{figure}[ht]
    \centering
    \includegraphics[width=\linewidth, trim={0 2.3cm 0 2.3cm}, clip]{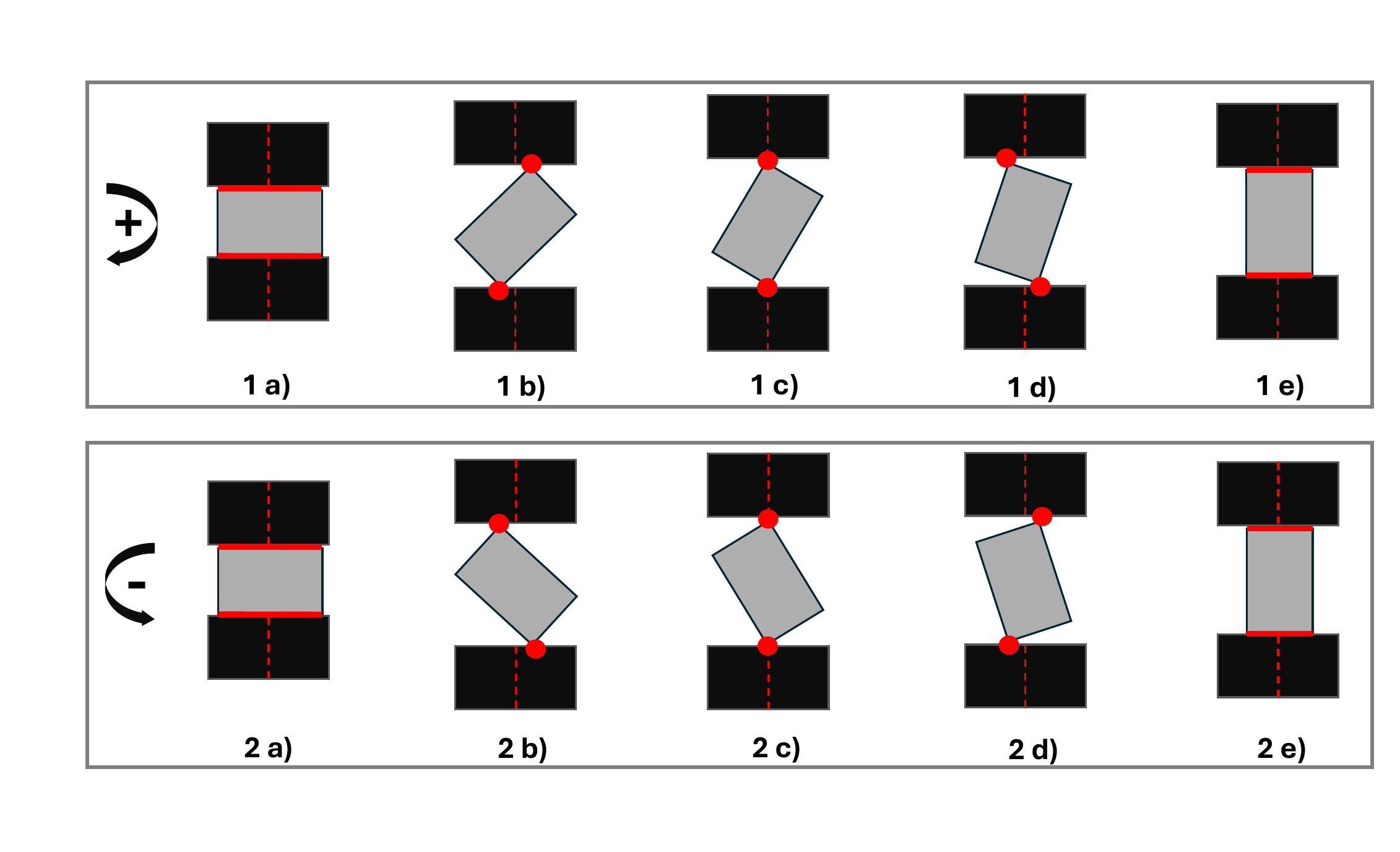}
    \caption{KET12 rotations inside the finger, viewed from above. }
    \label{fig:KET12_Rotation}
\end{figure}

The reference workpiece was a $50\times12\times8$\,mm KET12 block presented at a fixed height in a loose feeder. We take $x$ along the finger face and yaw about the insertion axis $z$ (coordinate system as in Figure \ref{fig:exp_setup}). The robot lifted the block 50\,mm before recording the pressure distribution. Deviations to the robot's grasp pose are applied, in both the $x$ axis and rotation. Deviation in the $y$ axis are mostly compensated by the self-centering mechanism of the fingers, not studied methodologically here but considered in Section \ref{sec:exp_valid}.  Rotations about $z$, as seen in Figure \ref{fig:KET12_Rotation}, often lead to a shift in the $x$ axis as the fingers deform to grasp the object.

\begin{figure}[ht]
    \centering
    \includegraphics[width=0.98\linewidth, height=3.8cm, keepaspectratio,
        trim={0 0 24cm 0}, clip]{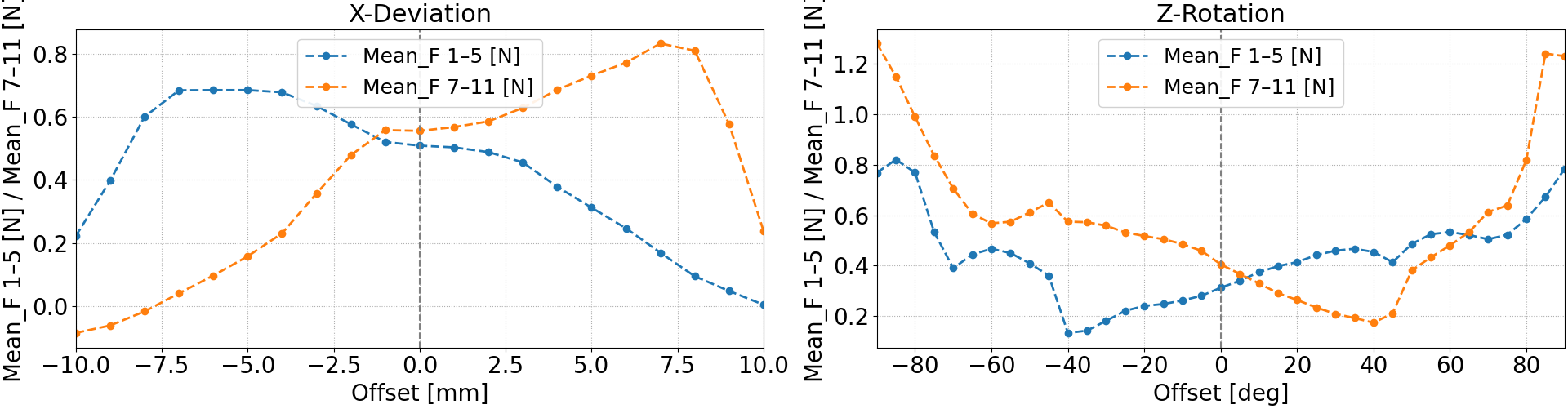}\\[3pt]
    \includegraphics[width=0.98\linewidth, height=3.8cm, keepaspectratio,
        trim={24.7cm 0 0 0}, clip]{Bilder/Mean15-711.png}
    \caption{Mean force taxel 1--5 and mean force taxel 7--11 diagrams.}
    \label{fig:mean_force}
\end{figure}

The mean forces of the two taxel columns are shown in Figure \ref{fig:mean_force}. The values change with lateral displacement along the $x$ axis, revealing a clear relationship between the displacement and the measured forces. However, the rotational measurements do not show a consistent trend, making it difficult to draw reliable conclusions about the rotational deviation.

Figure \ref{fig:KET12_Rotation} illustrates the different rotational positions of the KET12 block between the gripper fingers, viewed from above. The changing contact conditions, particularly the transition between face and corner contact, affect the measured force distribution.

\begin{figure}[ht]
    \centering
    \includegraphics[width=0.98\linewidth, height=4.8cm, keepaspectratio]
        {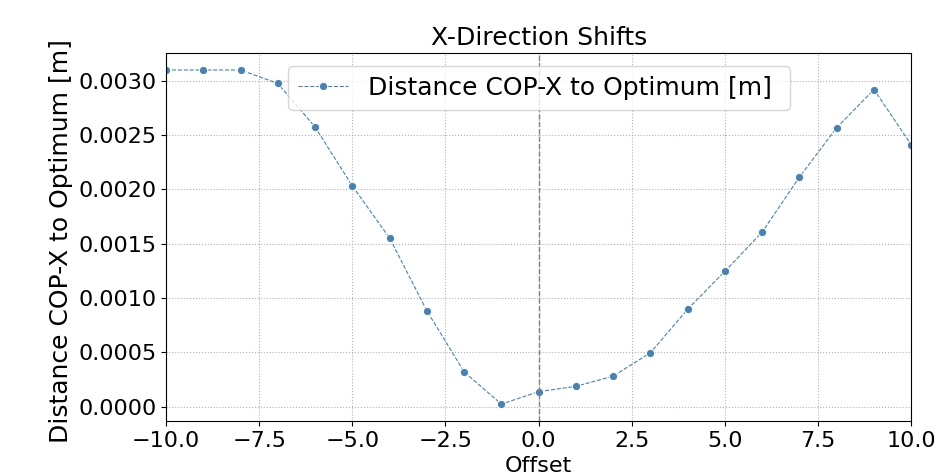}\\[3pt]
    \includegraphics[width=0.98\linewidth, height=4.8cm, keepaspectratio]
        {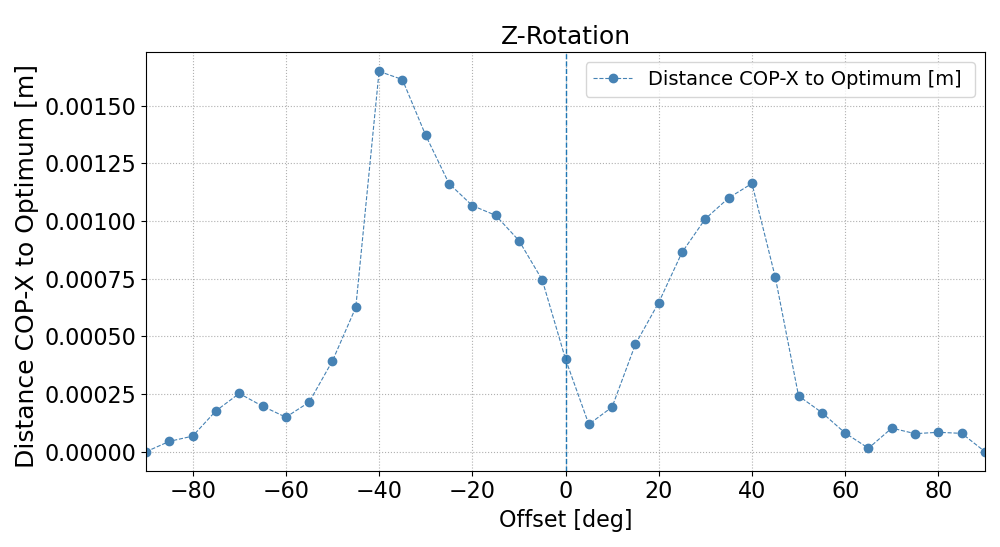}
    \caption{Absolute centroid displacement on the KET12 block versus imposed lateral pickup offset (top) and yaw (bottom). The magnitude is plotted to compare departures from center.}
    \label{fig:centroid}
\end{figure}

A similar evaluation of the distance between $CoP$ and optimum is shown in Figure \ref{fig:centroid}. The lateral displacement along the $x$-axis can be identified clearly. In contrast, the measurements during rotation exhibit significant discontinuities, which can be attributed to changing contact conditions as the object transitions between face and corner contact.

Other metrics showed weak or ambiguous trends and were therefore excluded from further analysis, leaving the row-wise mean forces and CoP as the most reliable indicators of lateral grasp deviations.

\begin{figure}[ht]
    \centering
    \includegraphics[width=0.5\linewidth]{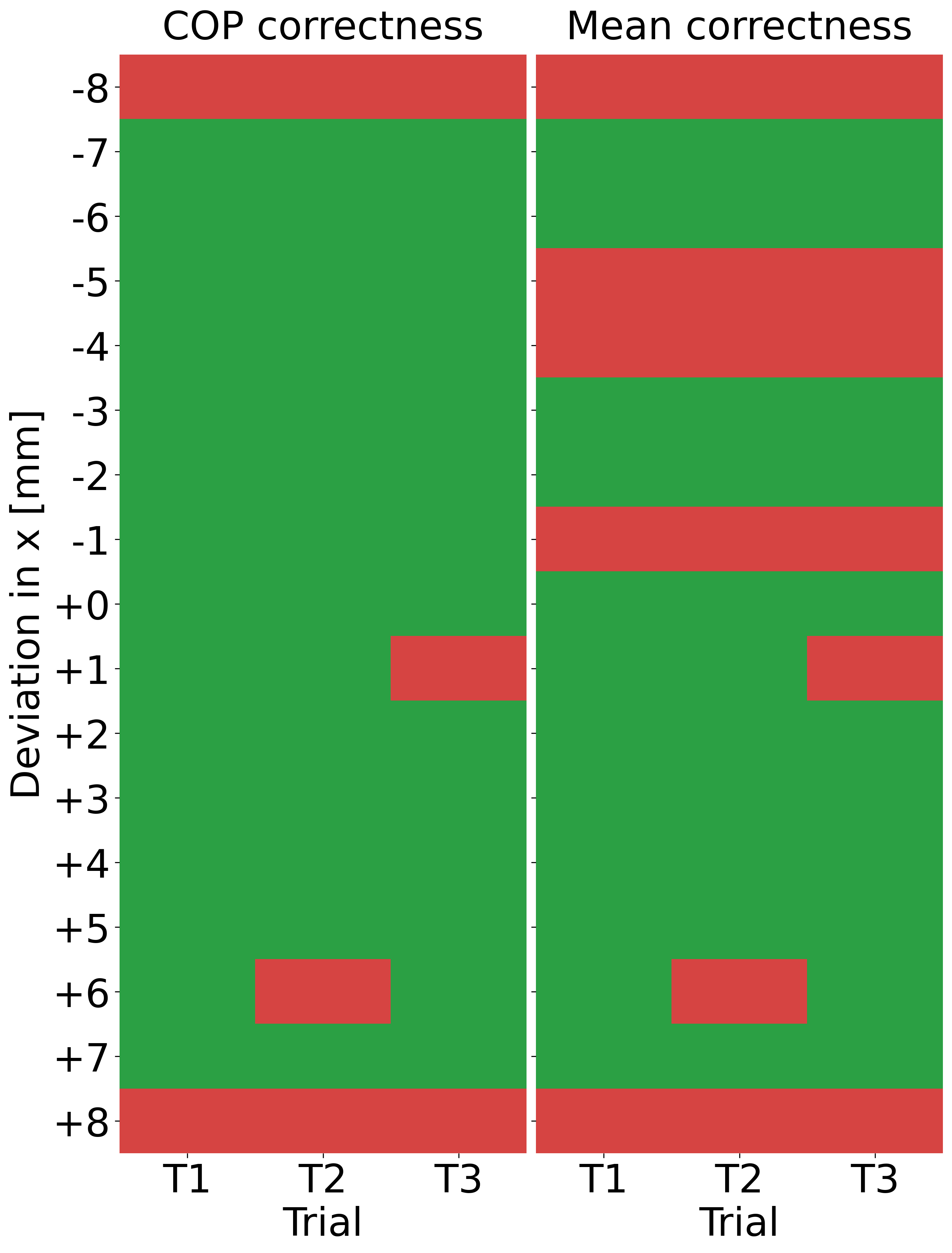}
    \caption{Traffic-light representation of using the two metrics ($CoP$ vs Mean 1-5 and Mean 7-11) for pose estimation of the grasped object.}
    \label{fig:traffic-light}
\end{figure}

\paragraph{Correcting grasp pose}
We test the ability of both the $CoP$ and mean force metrics to be used to correct the grasping pose. For a given computed metric, the nearest metric in a reference look-up table is found and the corresponding offset in $x$ is taken. Controlled deviations in $x$ from $\pm8$~mm is taken, tested in $1$~mm steps with three trials per offset. Both the $CoP$ and Mean offsets were used to derive a correction value, and this is compared to the true offset. A value less than 1~mm is considered  success, more a failure. The results can be seen in Figure \ref{fig:traffic-light}, where the $CoP$ performs better, achieving success in $43$ of the trials from $\pm 7$~mm. 

\section{Experimental validation \label{sec:exp_valid}}
To see how the tactile sensors can be used to improve position compensation in assembly tasks, we compare strategies on several NIST Task board assembly tasks. Pose uncertainty is introduced in both the grasping phase (object pose before grasp) and the insertion phase (workpiece pose). These two uncertainties are considered separately because the object pose in grasping can be sensed directly from the tactile sensors, whereas workpiece pose variation can only be indirectly sensed in the assembly process.

\subsection{Strategies compared}
\begin{figure}[ht]
    \centering
    \includegraphics[width=\linewidth]{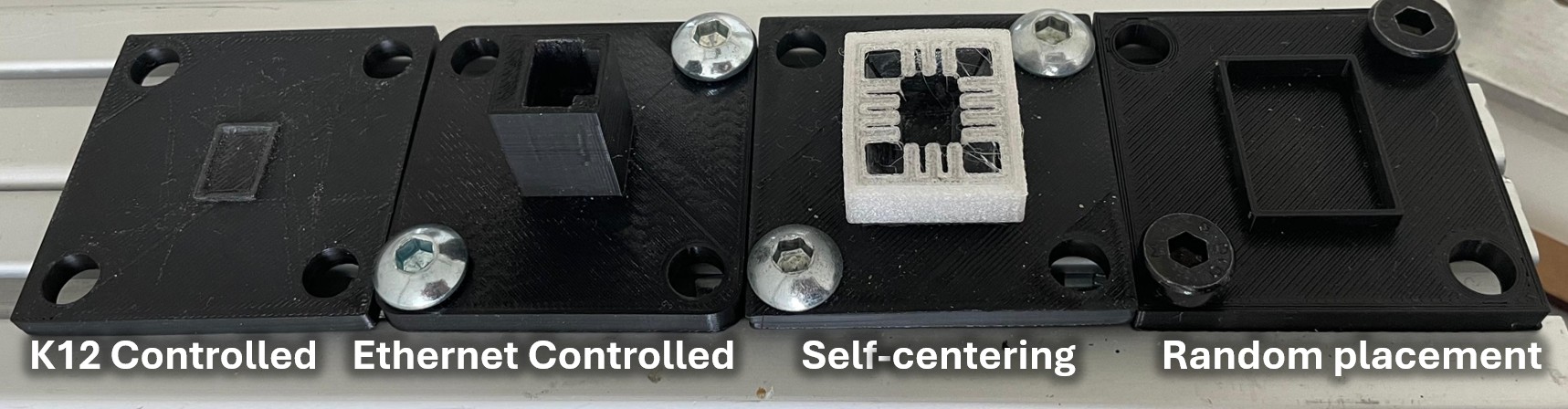}
    \caption{Feeding magazines, including the self-centering magazine which is used to re-set the K12 location during experiments so a controlled offset can be applied. \label{Feeding-magazine}}
\end{figure}

The following strategies are compared, applied in the grasping or insertion phases. 
\paragraph{Tactile grasping: direct correction and magazine regrasp}
After closing and lifting, the controller compares the signed $CoP$ displacement with the calibrated band for a centered grasp. The look-up table for the object gives a lateral offset, which is applied to the assembly pose (or center of the spiral search). \emph{Direct correction} uses this offset to shift the commanded insertion pose, or the center of the insertion spiral, while keeping the jaws closed. \emph{Magazine regrasp} first places the block on the K12 controlled magazine seen in Figure~\ref{Feeding-magazine}, then re-grasps using the offset from the $CoP$ estimate. Re-grasping can improve the contact area before insertion.

\paragraph{Search routines on insertion: blind and force-guided}
The blind routine tilts the block by $4^\circ$ from vertical to establish line contact with the borehole chamfer, and executes a preplanned outward spiral at the hole (4\,mm radius, 15 waypoints, nominally 1.8 turns, with 0.1\,mm descent per step). It then straightens for axial insertion.

The force-guided insertion search routine instead tests for edge contact with up to ten downward steps of 0.5\,mm. A rise of more than 0.2\,N in the finger's tangential force $F_x$ confirms contact. With a $4^\circ$ tilt, the tool scans at a 9\,mm radius for approximately 0.6 turns, then spirals inward (up to 35 waypoints over 2.1 turns; 1\,mm initial descent, then 0.1\,mm per step). A drop $F_{x,i-1}-F_{x,i}>0.55\,\mathrm{N}$ between successive readings indicates entry into the chamfer, with the threshold determined experimentally. From that location the robot executes a 15-point refinement spiral of 1.6 turns out to 5\,mm, then straightens for axial insertion. 

\subsection{KET12 benchmarking}
In the assembly experiments, deliberate positional deviations and rotations were introduced to evaluate the robustness of the different strategies. Specifically, displacements of up to $\pm8$~mm in the $x$-direction (parallel to the gripping surfaces) and $\pm 8$~mm in the $y$-direction (perpendicular to the gripping direction) were tested. In addition, rotational deviations around the z-axis were applied in steps from $\pm 15^\circ$ to $\pm 45^\circ$. The deviation is applied to either the graping object pose or the insertion pose, where insertion pose did not vary orientation.

Each deviation was repeated ten times, each attempt was evaluated according to a binary criterion: an attempt was classified as successful (yes) if the KET12 could be inserted into the hole. If, on the other hand, jamming occurred and complete insertion was not successful, the attempt was classified as unsuccessful (no).

\begin{table*}[ht]
\centering
\caption{Successful block insertions (\%) for separate offset sweeps when offsets occur in the grasp object and insertion workpiece. Ten attempts per setting; translations and yaw were swept separately. The time come from separate runs at a commanded tool speed of 250\,mm/s, from jaw closure to placement before release.}
\label{tab:comparison}
\small
\begin{tabular}{@{}llrrrrr@{}}
\toprule
Offset at & Strategy & $x$ & $y$ & Yaw & All & Time (s)\\
\midrule
Grasp  & No correction, no search & 11.76 & 29.41 & 48.33 & 24.75 & 0.904\\
       & No correction, blind spiral & 31.76 & 70.00 & 75.00 & 54.50 & 1.896\\
       & Tactile correction, no search & 92.35 & 81.76 & 70.00 & 84.50 & 0.948\\
       & Tactile correction, blind spiral & 97.65 & 83.53 & 86.67 & 90.00 & 1.880\\
       & Magazine regrasp, no search & 100.00 & 91.76 & 85.00 & 94.25 & up to 6.367\\
\midrule
Insertion & Blind spiral & 60.59 & 71.76 & 0.00 & 56.25 & 1.896\\
       & Force-guided spiral & 86.47 & 87.65 & 0.00 & 74.00 & up to 5.896\\
\bottomrule
\end{tabular}
\end{table*}

\subsubsection{Offset at grasp}
\begin{figure}[ht]
\centering
\includegraphics[width=\linewidth]{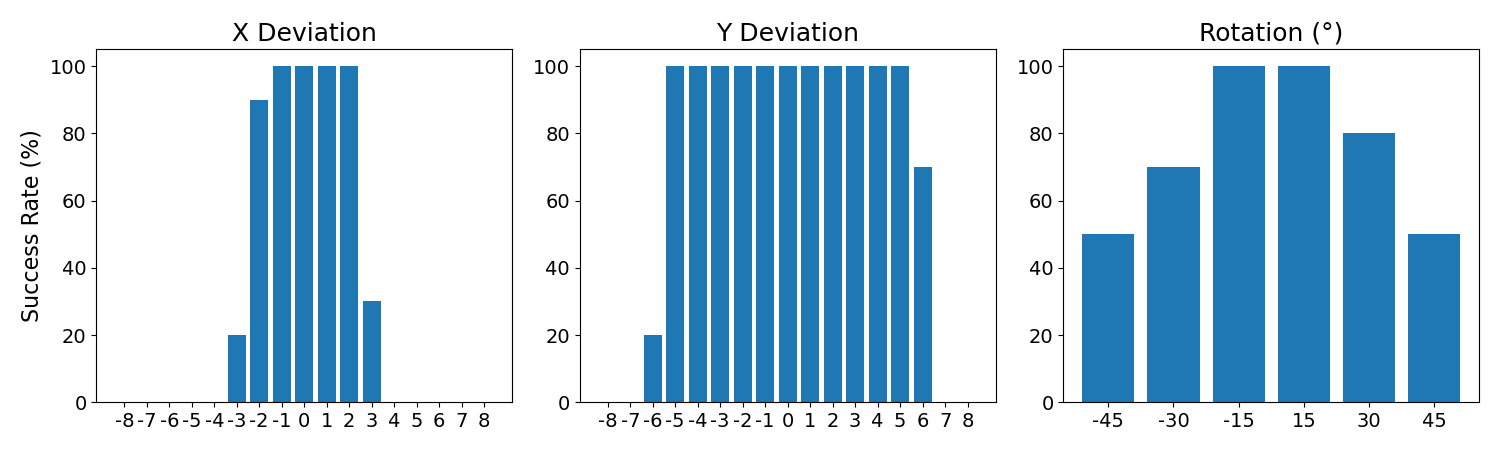}\\[3pt]
\includegraphics[width=\linewidth]{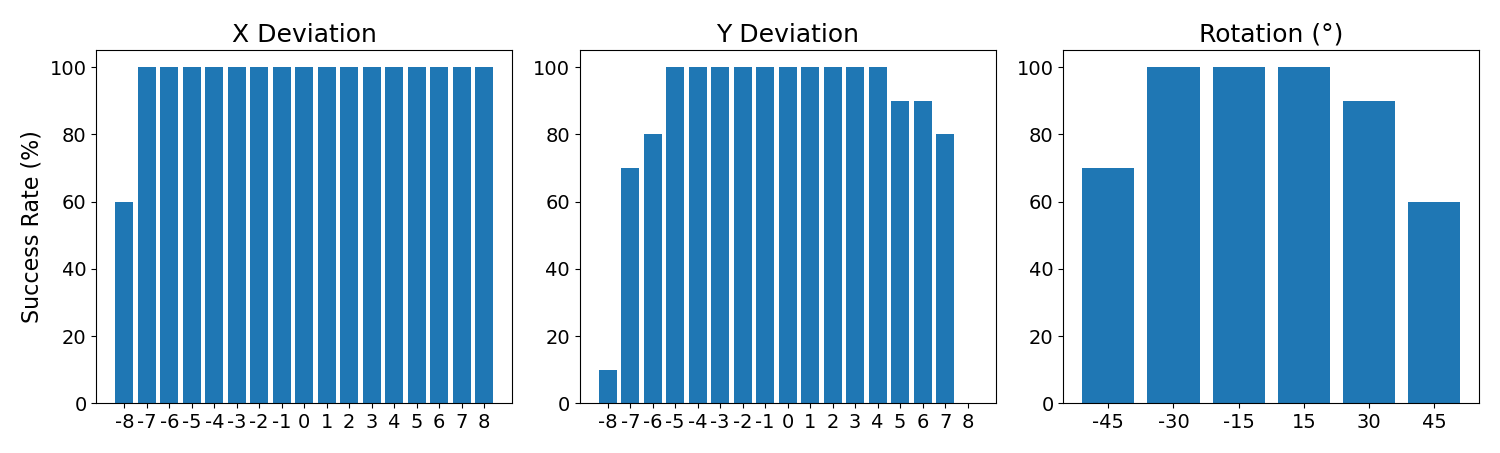}
\caption{Complete insertions over ten attempts per pickup offset. Both rows use the same blind spiral at the hole. The upper row uses the nominal center; the lower row shifts the center using the $x$ offset estimated from the $CoP$ after pickup.}
\label{fig:sweeps}
\end{figure}

Deviations in the position and rotation of the pickup location are tested. Figure~\ref{fig:sweeps} compares with and without direct correction using blind insertion search. Table~\ref{tab:comparison} shows the strongest effect along $x$, the direction measured by the centroid: success rose from 31.76\% to 97.65\%. Across all pickup settings the corresponding gain was from 54.50\% to 90.00\%. Regrasping achieved the highest pooled success (94.25\%), but required another release and closure, which is reflected in the additional time required.

\subsubsection{Offset at insertion}
Tacile sensors can also improve the effectiveness of an insertion search strategy, as seen by the offset at insertion section of Table~\ref{tab:comparison}. The tactile-guided spiral raised success from 60.59\% to 86.47\% for $x$ offsets and from 71.76\% to 87.65\% for $y$ offsets. However, time required is almost tripled.

\begin{figure}[htbp]
    \centering
    \begin{minipage}[c]{0.46\columnwidth}
        \centering
        \includegraphics[height=2.8cm, keepaspectratio]{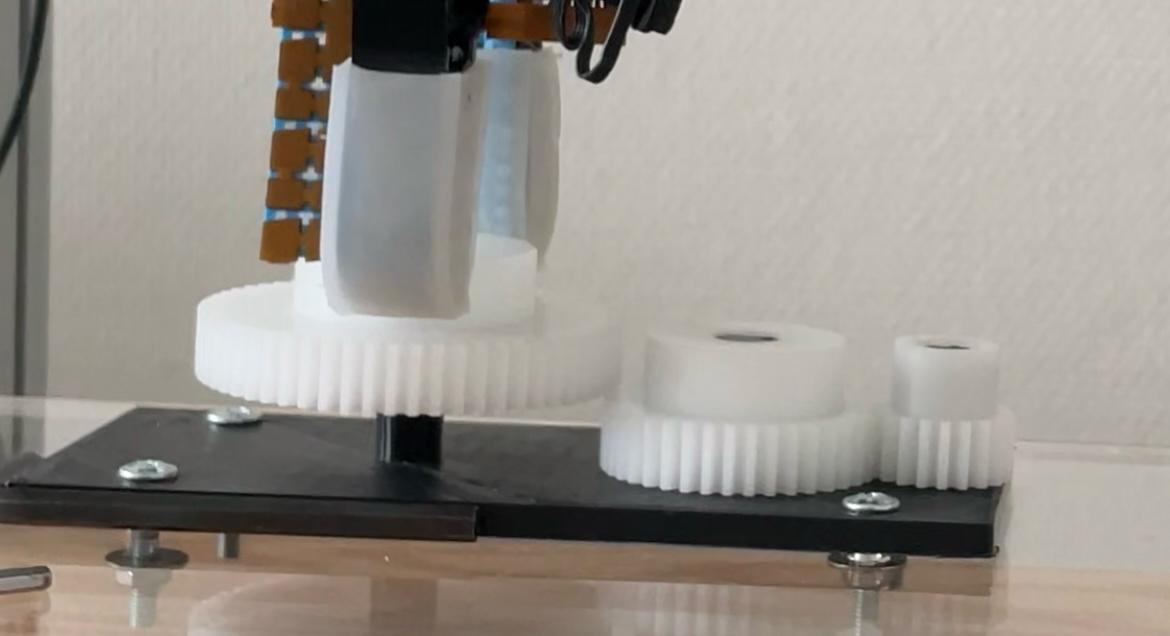}
    \end{minipage}
    \hspace{0.02\columnwidth}
    \begin{minipage}[c]{0.46\columnwidth}
        \centering
        \includegraphics[height=2.8cm, keepaspectratio]{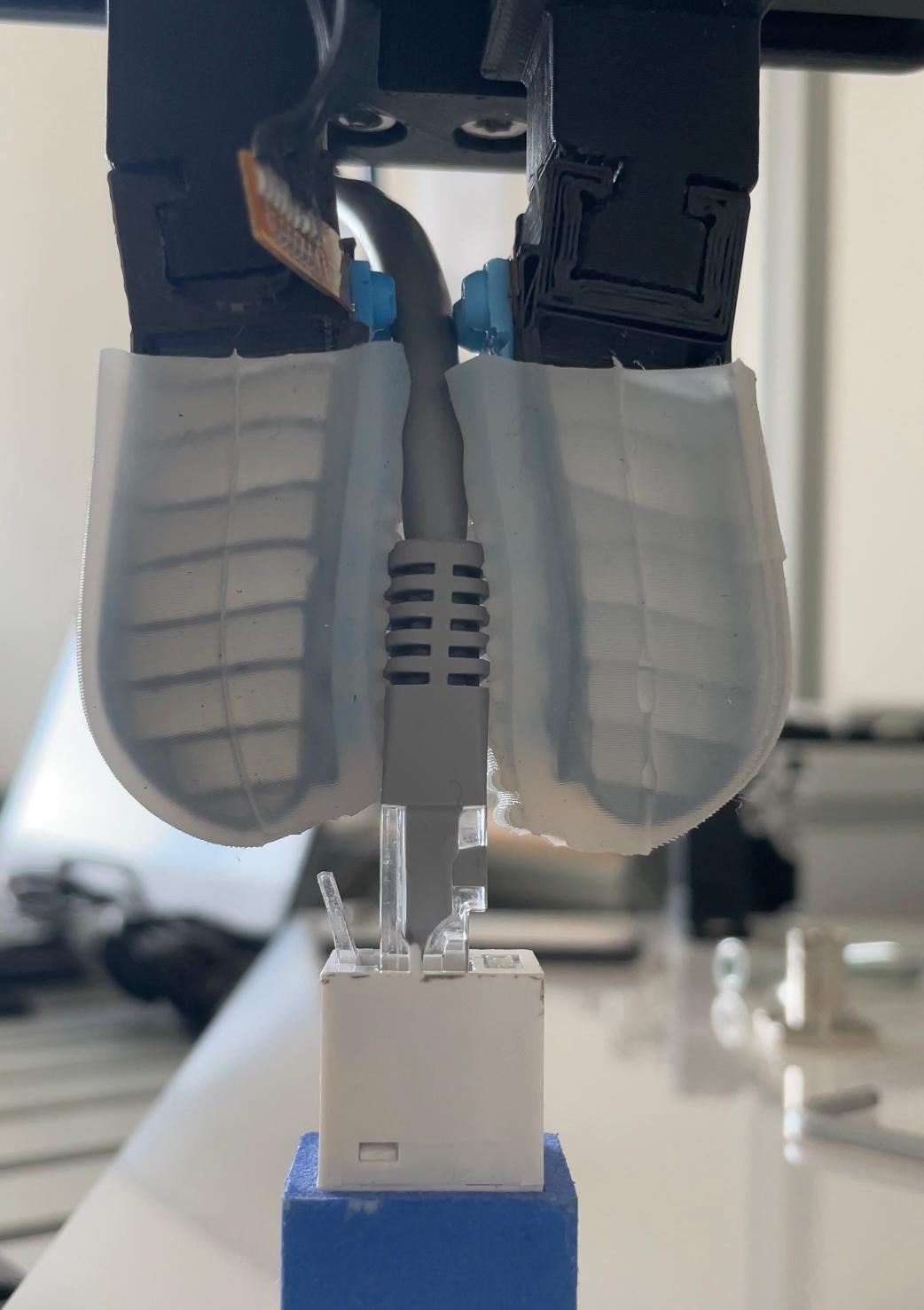}
    \end{minipage}
    \caption{Gear meshing (left) requires tooth alignment in addition to centring on the pin. In the Ethernet task (right), the locking tab must remain free while the cable can exert a moment on the grasp.}
    \label{fig:transfer}
\end{figure}

\subsection{Execution time and repeatability}
The time from gripper closing to gripper release after assembly. The robot cartesian speed limits are set to $250$ mm/sec with accelerations of $2000$ mm/s$^2$. The times are reported in Table \ref{tab:comparison}. Most of the time penalty came from executing more motion, not from reading the tactile sensor. Without a spiral, a directly corrected trajectory took 0.948\,s versus 0.904\,s uncorrected. With a spiral, both took about 1.9\,s. The timing runs do not establish a speed advantage for either spiral case. In contrast, force-guided target search took about 1.18\,s at nominal alignment, about 4.53\,s in examples with 2\,mm of $y$ or 3\,mm of $x$ offset, and up to 5.896\,s.

\subsubsection{Random placement of KET12}
\begin{figure}[ht]
\centering
\includegraphics[width=.3\linewidth]{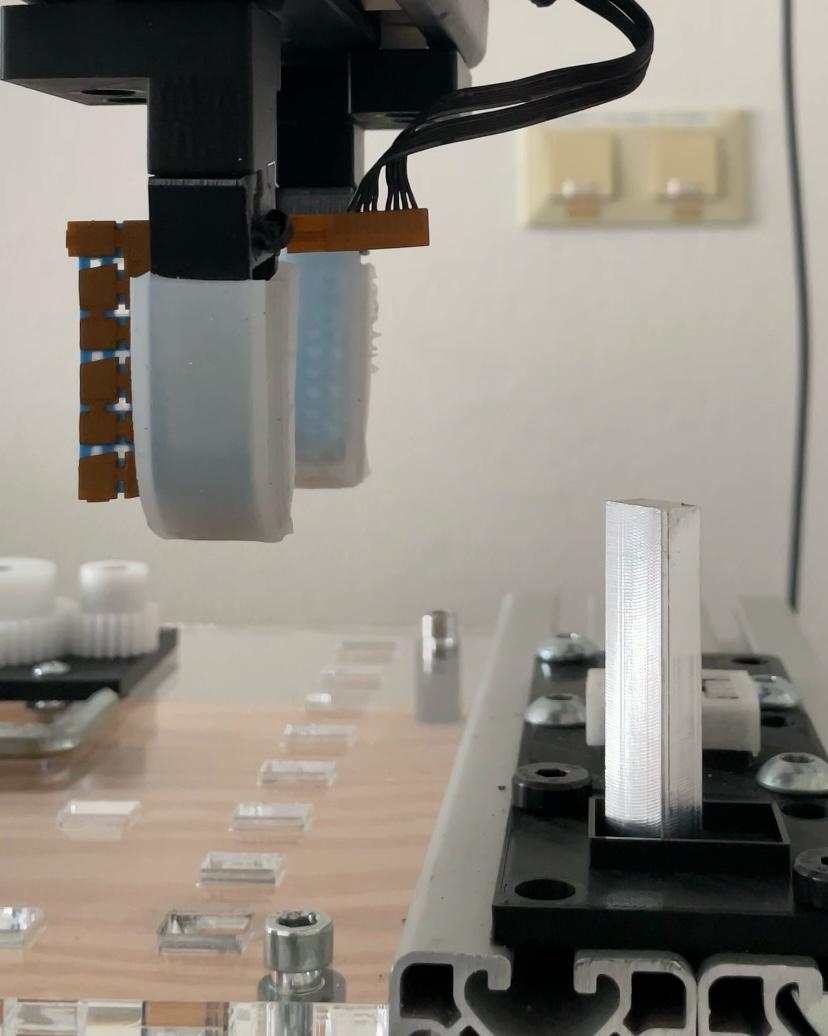}\hfill
\includegraphics[width=.3\linewidth]{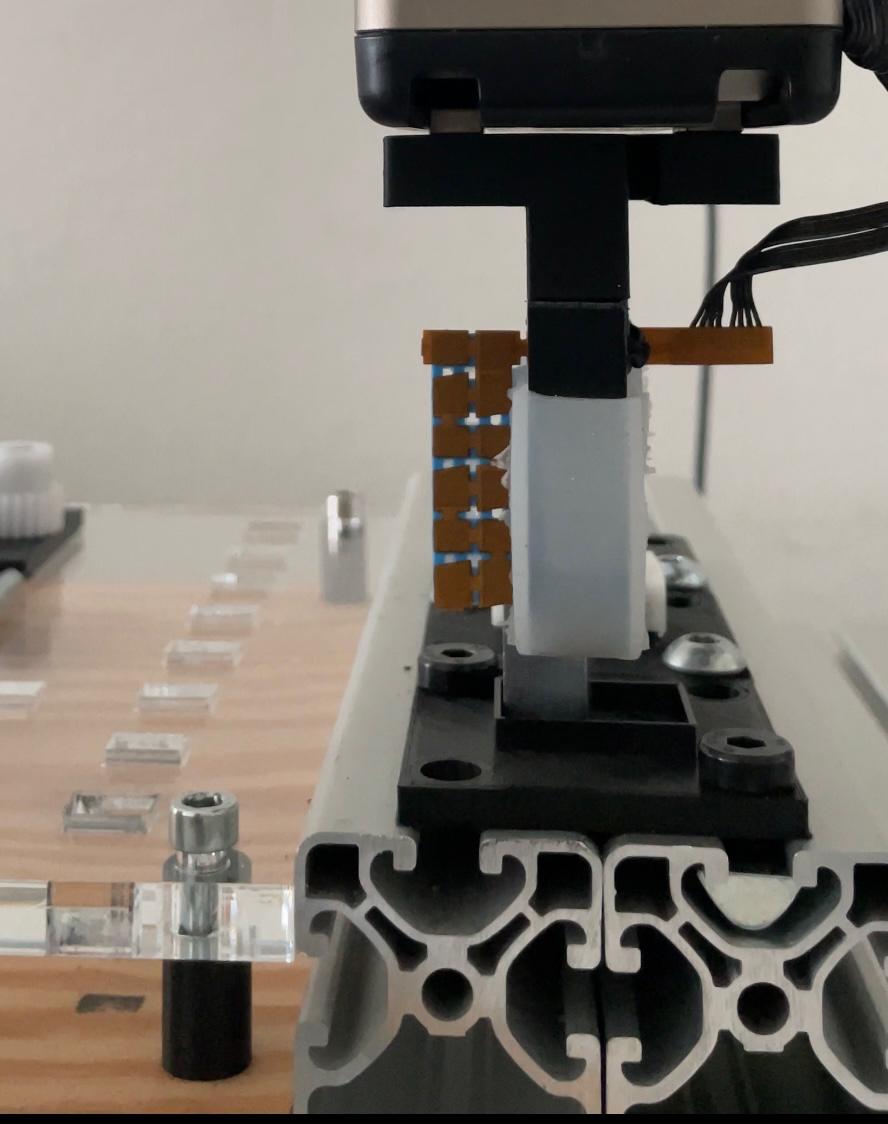}\hfill
\includegraphics[width=.3\linewidth]{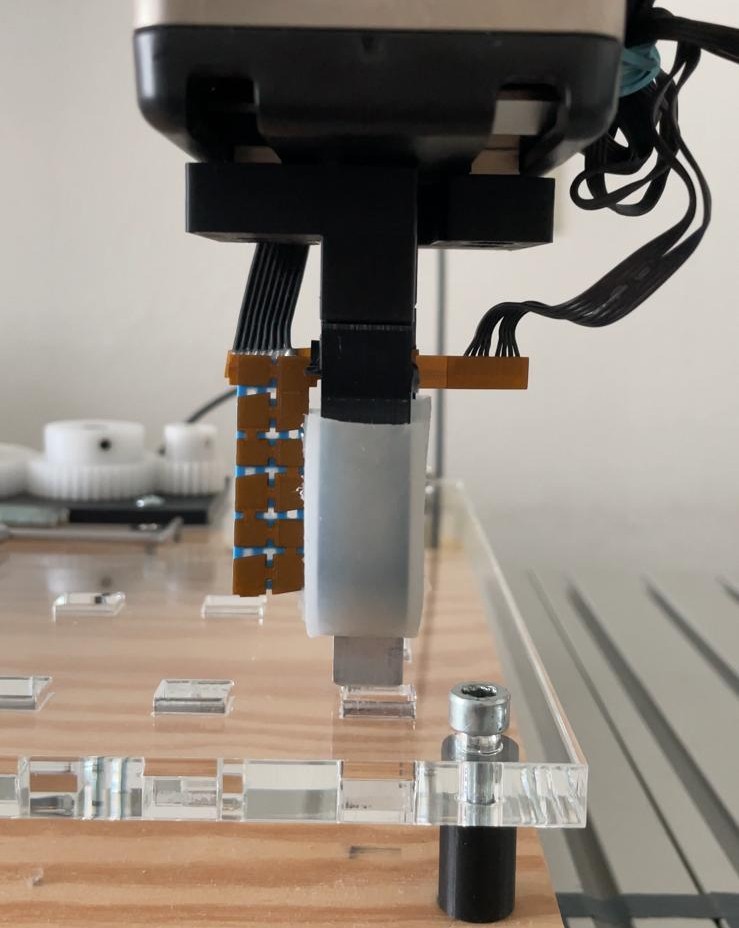}
\caption{KET12 assembly sequence in the random-placement test. The initial block position varies within the bounding fence on the left; tactile direct correction and blind search are used for assembly.}
\label{fig:random-pickup}
\end{figure}

To more accurately evaluate the performance in an unstructured grasp, where positional offsets and rotations will co-occur, the block is manually and randomly positioned within $\pm7$\,mm in $x$ and $\pm3$\,mm in $y$ via a bounding fence seen in Figure \ref{fig:random-pickup}. The tactile correction followed by blind search in insertion is used, successfully inserting the part in 289 of 300 trials (96.3\%; approximate 95\% binomial confidence interval by normal approximation, 94.2--98.5\%). The exact distribution of the initial positions and the causes of individual failures were not further analyzed.

\subsection{Transfer to a gear and a cabled connector}
To investigate if the approach generalizes to grasped objects which have a more complex exterior geometry, we apply the same strategy to two other objects from the NIST task board as shown in Figure~\ref{fig:transfer}; a gear and ethernet plug. 

\begin{figure}[ht]
\centering
\includegraphics[width=.45\linewidth]{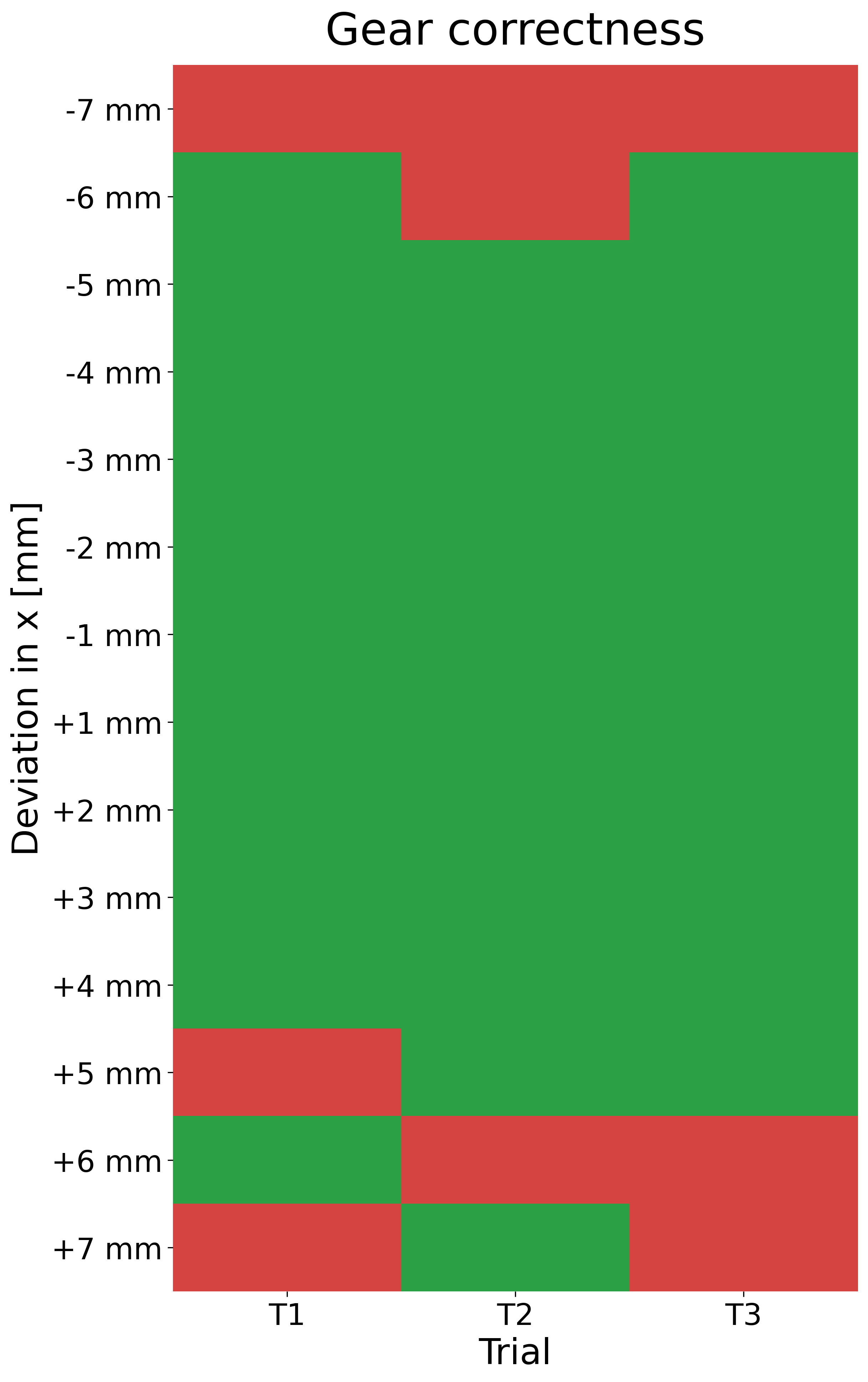}\hfill
\includegraphics[width=.45\linewidth]{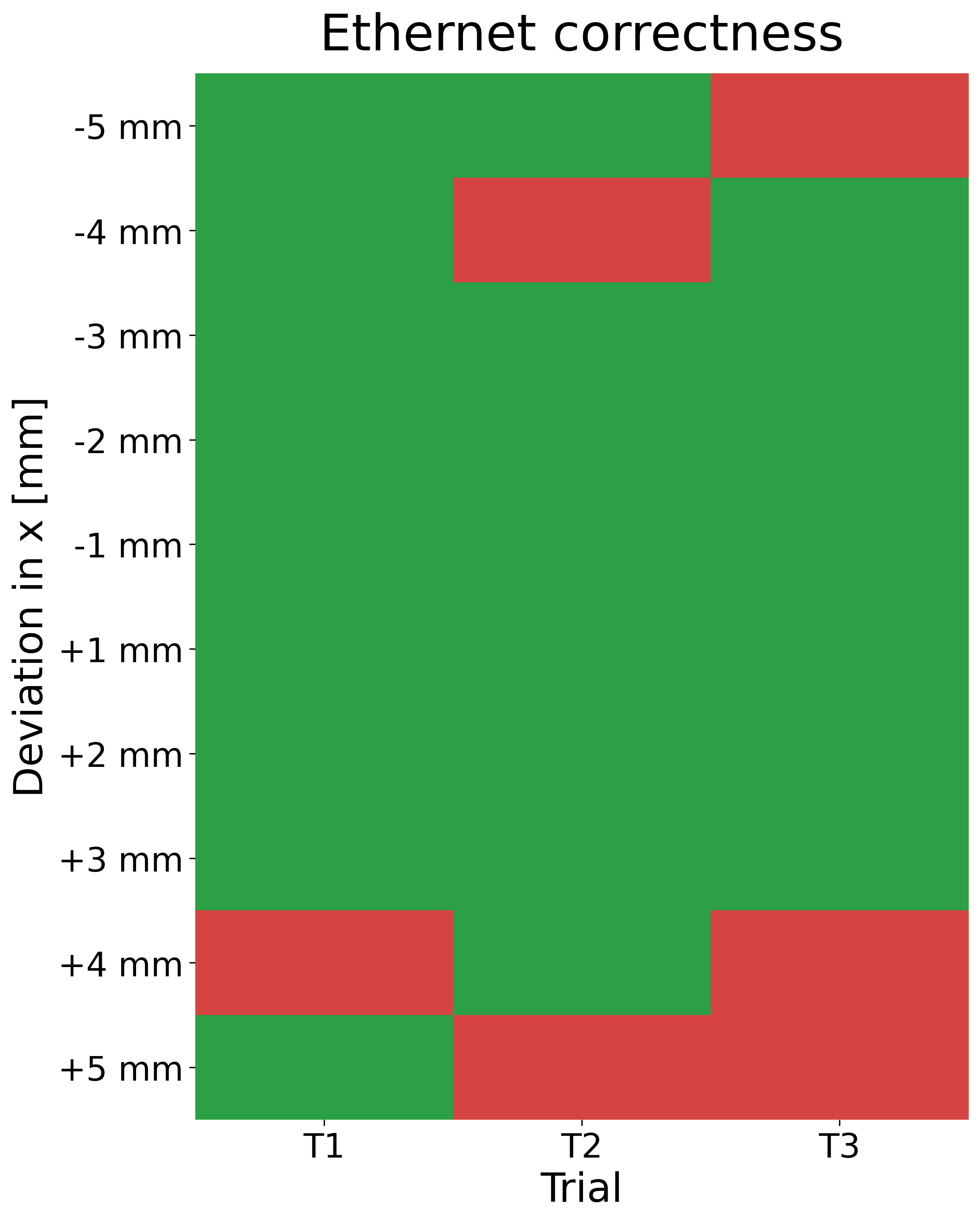}
\caption{Traffic-light results by imposed lateral pickup offset for the gear (left) and cabled Ethernet connector (right). Green and red cells denote successful and unsuccessful trials, respectively. Failures become more frequent at the ends of the tested ranges.}
\label{fig:transfer-trials}
\end{figure}

Both objects were tested using tactile correction, followed by blind search during insertion. For each object, an object-specific lookup table was required to map the measured CoP values to the corresponding lateral position deviations, as the relationship between CoP and displacement depends on the object geometry. The resulting tolerance windows (within which position deviations can be compensated and peak force in the assembly direction can be seen in Table~\ref{tab:transfer}, and the success/failures can be seen in Figure \ref{fig:transfer-trials}. The Ethernet connector was tested only within a range of $\pm 5 $ mm due to its smaller gripping area. For the gear, its geometry reduces the available contact area, which limits the robustness of the grasp.

\begin{table}[ht]
\centering\small
\caption{The tolerance range achieved using the proposed method for pose correction, as well as the peak force which can be applied in the vertical assembly direction.}
\label{tab:transfer}
\begin{tabular}{@{}lcc@{}}
\toprule
Part & Tol. in $x$ (mm) & Peak assm. force (N)\\
\midrule
Block & $\pm7$ & 15.04\\
Gear & $\pm5$ & 28.63\\
Ethernet plug & $\pm3$ & 19.39\\
\bottomrule
\end{tabular}
\end{table}

\section{Limitations and conclusion}
Limitations of the finger design and sensors include: limited spatial resolution of the taxels; ferromagnetic objects interfere with the sensors; maximum of 28.6~N of assembly force. Limitations of the signal processing include: needing an object-specific calibration for $CoP$ to translation; inability to handle rotations in the grasp plane beyond approximately $\pm 45^\circ$; long-term drift may affect performance and was not studied.

In conclusion, simplified tactile signal processing can allow for compensation of object pose in assembly tasks. Directly correcting for center of pressure $CoP$ deviation provides an major improvement in allowable tolerance in $x$, $y$ and rotation with minimal time costs. Combining this with search strategies improves success rate further, but takes more time.
Additionally, force-guided search using tactile information can improve the success rate of spiral search on insertion from $56\%$ to $74\%$, but can triple the time required.

\clearpage
\bibliographystyle{IEEEtran}
\bibliography{lib}

\end{document}